\PassOptionsToPackage{capitalize}{cleveref}
\documentclass[]{fairmeta}
\makeatletter
\providecommand\@LN[2]{}
\providecommand\@LN@col[1]{}
\makeatother

\setcitestyle{numbers,square}
\makeatletter
\csname NAT@sorttrue\endcsname
\csname NAT@cmprstrue\endcsname
\makeatother

\usepackage{amsmath,amsfonts,bm}

\def\eqref#1{equation~\ref{#1}}

\def\1{\bm{1}}

\DeclareMathAlphabet{\mathsfit}{\encodingdefault}{\sfdefault}{m}{sl}
\SetMathAlphabet{\mathsfit}{bold}{\encodingdefault}{\sfdefault}{bx}{n}

\usepackage{xspace}
\usepackage{flafter}
\usepackage{float}
\usepackage{algorithm}
\usepackage{algpseudocode}
\usepackage{amssymb} %
\usepackage{wrapfig}   %

\newcommand{\framework}{\textsc{OmniStream}\xspace}
\newcommand{\dataset}{\textsc{OmniStream-Instruct}\xspace}
\newcommand{\bench}{\textsc{OmniStream-Bench}\xspace}

\usepackage{xcolor}
\usepackage{array}
\usepackage{booktabs}
\usepackage{colortbl}
\usepackage{tabularx}   %
\newcolumntype{R}{>{\raggedleft\arraybackslash}X}
\newcolumntype{C}{>{\centering\arraybackslash}X}
\newcolumntype{L}{>{\raggedright\arraybackslash}X}

\definecolor{tabblue}{HTML}{005CAF}    %
\definecolor{tabhead}{HTML}{DCEEF8}    %
\definecolor{tabours}{HTML}{CFE6F5}    %
\definecolor{tabgrey}{HTML}{EFF1EE}    %
\definecolor{tabmuted}{HTML}{6E7276}   %
\colorlet{metablue}{tabblue}           %

\newcommand{\tabhead}{\rowcolor{tabhead}}
\newcommand{\tabgrouprow}{\rowcolor{tabgrey}}
\newcommand{\tabgroup}[2]{\multicolumn{#1}{l}{\textcolor{tabblue}{\textbf{#2}}}}
\newcommand{\tabtotal}{\rowcolor{tabgrey}}
\newcommand{\oursrow}{\rowcolor{tabours}}
\newcommand{\best}[1]{\textbf{\textcolor{tabblue}{#1}}}

\newcommand{\gain}[1]{{\scriptsize\textcolor{tabblue}{\textbf{#1}}}}

\title{Learning Transferable Interaction Capabilities in Omni-modal LLMs}

\author[1,2]{Xingrui Wang}
\author[1]{Nilesh Kulkarni}
\author[1]{Varun Nagaraja}
\author[2]{Alan Yuille}
\affiliation[1]{Meta}
\affiliation[2]{Johns Hopkins University}
\abstract{Omni-modal large language models (Omni-LLMs) integrate vision, audio, and text for a joint understanding of multimodal content. However, multimodal understanding capabilities do not necessarily transfer to multimodal interaction, where users communicate with models through speech and multimodal inputs arrive as temporally interleaved streams across multiple turns.
To enable this interaction capability, we introduce \textbf{\framework{}}, a framework that combines a new data pipeline and a post-training strategy to adapt Omni-LLMs to this interaction setting. First, we develop a data synthesis pipeline to construct \textbf{\dataset{}} (94.6K turns across 63.4K conversations), where users directly query models through natural speech embedded in scene audio and engage in multi-turn conversations with follow-up requests. We also introduce \textbf{\bench{}} to evaluate both single-turn spoken-query understanding and multi-turn conversational interaction.
To adapt Omni-LLMs to this spoken interaction interface while retaining their existing multimodal capabilities, we introduce \textbf{Verified Sampling Fine-Tuning (VSFT)}, which samples correct training targets from a distribution close to that of the pretrained model.
To evaluate generalization, we adapt three families of Omni-LLM backbones. Our experiments show that, compared with the base models, \framework{} improves both single-turn spoken-query understanding and multi-turn interaction on internal task, while also achieving gains on external benchmarks with different modality configurations, including single-turn spoken audio-visual QA, streaming audio-visual interaction, video-text conversation, and audio-only conversation. Specifically, on Qwen3-Omni, multi-turn accuracy increases from 20.1\% to 42.6\%, with additional gains of 10.7, 7.5, and 2.5 percentage points on QIVD, EgoConv, and OmniMMI, respectively.

}
\date{\today}
\metadata[Project Page]{\url{https://xingruiwang.github.io/projects/omnistream/}}
\metadata[Code]{\url{https://github.com/facebookresearch/Omnistream}}

\begin{document}

\maketitle

\noindent
\begin{minipage}{\textwidth}
  \centering
  \includegraphics[width=\linewidth]{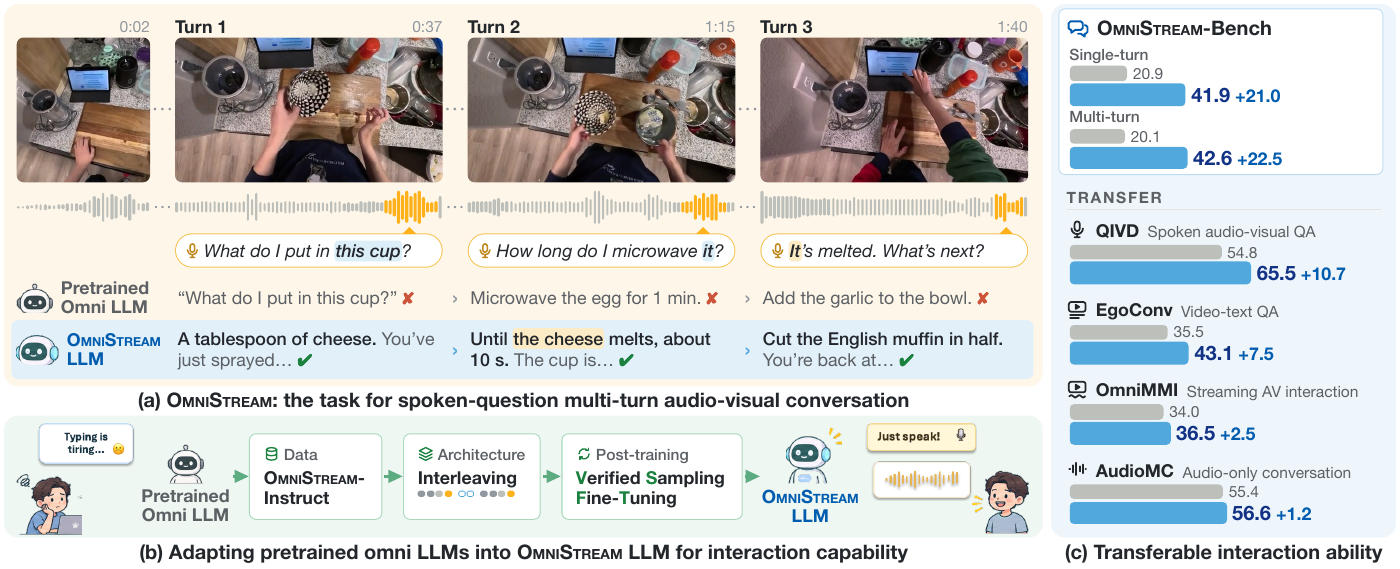}
  \captionof{figure}{
  \textbf{Adapting pretrained Omni-LLMs for spoken interaction.}
  \textbf{(a)} In a spoken multi-turn cooking conversation, \framework{} answers from the scene and
  earlier turns, unlike the pretrained model.
  \textbf{(b)} \framework{} adapts a pretrained Omni-LLM with \dataset{}, an interleaved input
  architecture, and Verified Sampling Fine-Tuning (VSFT).
  \textbf{(c)} Qwen3-Omni-30B accuracy on \bench{} and transfer benchmarks.}
  \label{fig:hero-teaser}
\end{minipage}
\par\vspace{0.5em}

\vspace{-2em}
\section{Introduction}
\label{sec:intro}
\vspace{-0.5em}
Omni-modal large language models (Omni-LLMs) integrate vision, audio, and language in a unified model~\citep{qwen3omni,nemotron3omni,gemini,musespark} and has achieved strong performance across multimodal understanding benchmarks~\citep{dailyomni,worldsense,xmodbench,mmau}. These models provide foundations for interactive AI agents on edge devices and in robotics.

\begin{wrapfigure}{r}{0.36\textwidth}
  \centering
  \includegraphics[width=\linewidth]{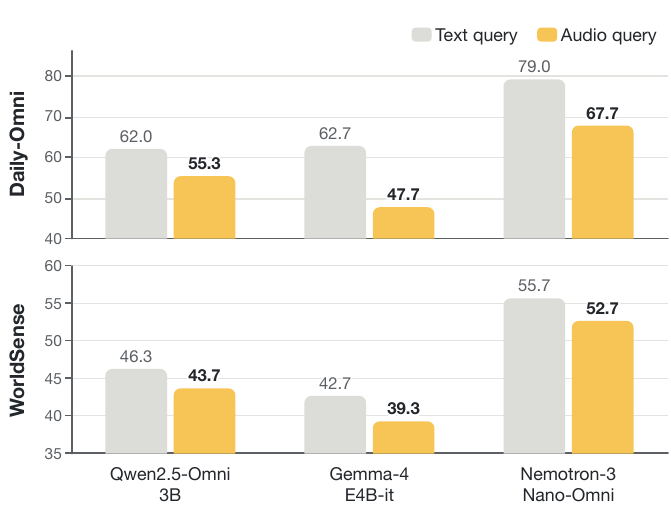}
  \caption{Accuracy (\%) when the same questions are asked as text or as audio,
  on Daily-Omni and WorldSense. The y-axes start at 40\% and 35\%.}
  \label{fig:query-gap}
\end{wrapfigure}

Nevertheless, strong multimodal understanding does not necessarily ensure effective multimodal interaction. The first challenge in real-world interaction is that users often ask questions directly through speech and accompanied by visual cues compared with text-based questions in Omni-LLM benchmarks~\citep{dailyomni,worldsense,xmodbench}. For example, such as asking ``What is this?'' while pointing at an object. In other words, multimodal content should be both context and the query. This shift in the modality of instructions can change model behavior and lead to a performance gap~\citep{lin2025voice,cuervo2026closing}. As shown in \cref{fig:query-gap}, replacing text questions with synthesized speech reduces accuracy by up to 15.0 percentage points across Omni-LLMs.
The second challenge is the dependence on \textit{multi-turn conversational history}, as users often make follow-up requests that refer to previous dialogue and observations. As shown in \cref{fig:hero-teaser}(a), a user naturally asks ``What's next?'' while cooking. This simple query requires the model to integrate conversational history, visual understanding, temporal grounding, and external knowledge, a capability often overlooked in multimodal understanding benchmarks.

To bridge these gaps, we introduce \framework{}, a family of Omni-LLMs adapted for spoken multi-turn interaction over audio-visual streams.
Given the scarcity of real-world interaction recordings, we develop a data synthesis pipeline to better approximate natural spoken interaction than existing benchmarks~\cite{omniinteract,xie2026aim}. We emphasize three aspects: (1) \textbf{Domain coverage}, spanning egocentric, exocentric, third-person videos, and audio-only conversations; (2) \textbf{Task diversity}, generating temporally grounded QA pairs from audio-visual captions across diverse question types; and (3) \textbf{Naturalism}, simulating context-dependent follow-ups, elliptical queries, and synthesized speech with varied speaking styles, pauses, voices, volume, and noise. After verifying answer grounding and cross-turn consistency, the resulting \dataset{} contains 94.6K turns across 63.4K conversations. We further introduce \bench{} to evaluate both single-turn spoken-query understanding and multi-turn interaction over audio-visual streams.

Building on this dataset, we study how to adapt pretrained Omni-LLMs to the new interaction setting through both input representation and post-training. First, we organize audio-visual observations and dialogue responses into temporally interleaved blocks to support spoken multi-turn interaction. Beyond the input format, our goal is to learn new interaction behaviors without compromising existing multimodal capabilities. However, standard supervised fine-tuning (SFT) can improve interaction at the cost of existing performance. To address this trade-off, we introduce \textbf{Verified Sampling Fine-Tuning (VSFT)}. Building on sampling-based fine-tuning~\citep{karan2026finetuning}, VSFT prioritizes verified responses sampled from the frozen pretrained model, with reference fallback and the standard SFT objective, enabling adaptation while retaining existing capabilities.

We evaluate \framework{} on our in-domain \textbf{\bench{}}
and external benchmarks covering spoken audio-visual QA,
video-text interaction, and audio-only conversation~\citep{qivd,egowearbench2026,omnimmi,audiomc}.
Across Qwen3-Omni, Nemotron, and Gemma, our models achieve
16.4--29.2 percentage-point gains in single-turn accuracy,
with multi-turn accuracy improving from 20.1\% to 42.6\%
on Qwen3-Omni.
These improvements transfer across modalities while
preserving audio-only conversation performance.
Controlled experiments further show that VSFT with selective
adaptation outperforms reference-answer SFT on all four
external benchmarks at comparable in-domain accuracy.

Our main contributions are:
\begin{itemize}
    \item We identify a performance gap of up to 15.0 percentage points between text and spoken queries in pretrained Omni-LLMs, and formulate spoken interaction over causal audio-visual streams.
    \item We develop a data synthesis pipeline to construct \dataset{}, embedding spoken requests into scene audio and \bench{}
    \item We adapt Omni-LLMs through an interleaved input architecture and \textbf{VSFT}. Across three backbones, our models improve multi-turn spoken interaction and transfer to external multimodal benchmarks while retaining pretrained capabilities.
\end{itemize}

\section{Related Work}
\label{sec:related}

\subsection{Omni-LLMs and Interaction Models}

Omni-LLMs unify vision, audio, and language in a single model~\citep{qwen25omni,qwen3omni,nemotron3omni,gpt4o,gemini,musespark,baichuanomni15,mingomni} and carry broad multimodal knowledge. Interaction models brings a new input format start from  spoken dialogue models converse through audio~\citep{moshi,xie2026aim,personaplex,salmonnduo,voicechat2026,d2duplex,multitalk2026,steerduplex} while video input, and also text query based on visual streams~\citep{videollmonline,mmduet,dispider,mmduet2,proactvl,joyaivl,vinci2}.Recent omni-modaly interaction models combine audio and video through dedicated models and systems~\citep{inking,interactiveomni,omnilive,streamomni,duplexomni,gander2026,huang2026video,egovoice}.However, it remains unclear how to effectively adapt pretrained
Omni-LLMs for spoken interaction and whether the learned interaction capabilities can transfer to existing multimodal tasks.
\vspace{-0.3em}
\subsection{Omnimodal Conversation  Benchmarks}
\vspace{-0.3em}
Most audio-visual benchmarks pose text questions about a clip or stream~\citep{dailyomni,worldsense,omnipro,streamarena,teleego,river2026,phostream,ipibench,egosocial,omni_duplexeval,streamingbench,ovobench,proactivevideoqa}, so the request never passes through audio. Yet the same query spoken rather than written changes model answers~\citep{repopespk,saidaloud2026}. Benchmarks with spoken requests, including streaming interaction settings~\citep{dive2026,omniinteractscope}, record them from human speakers~\citep{qivd,ecogbench,multivox,videofdb}, synthesize them~\citep{omnimmi,omniassistbench,voiceassistanteval,egovoice}, or combine both~\citep{omniinteract,odubench,omnismarthome,oasis2025}, and several keep the request inside the scene audio~\citep{qivd,ecogbench,omniinteract,odubench,omniassistbench,omnismarthome,egovoice}. Follow-up requests that depend on earlier turns appear in a few of them~\citep{omnimmi,odubench,omniassistbench,voiceassistanteval}, although models lose accuracy when the same questions are asked within a conversation~\citep{returnbench}; spoken dialogue, including multi-turn conversation, is also studied without vision~\citep{audiomc,c3bench,mtrduplexbench,m3duplexbench,interactionbench,echochain,mist2026,fullduplexbench,fdbv2,fdbv3,duplexmpe,flexi2025,wearvox}. Most of these resources are evaluation sets; larger training sets with spoken visual input cover single-turn questions over images~\citep{oasis2025} or proactive spoken guidance~\citep{egovoice}. \textbf{\dataset{}} complements these with training-scale conversations whose scene-grounded requests are spoken into the original scene audio and whose follow-ups depend on the dialogue history.

\vspace{-0.3em}
\subsection{Post-Training Strategies for Adaptation}
\vspace{-0.3em}
Fine-tuning pretrained models, from LLMs to video generators,
can introduce distribution shift and degrade existing capabilities~\citep{yang2024sdft,karan2026finetuning}.
Prior work mitigates this through data mixing~\citep{scialom2022finetuned,ibrahim2024simple,dong2024abilities,huang2024ssr,sun2026talking}
and model-generated supervision.
RL methods such as GRPO~\citep{shao2024deepseekmath,deepseekr1}
learn from reward feedback, while on-policy distillation~\citep{agarwal2024onpolicy} transfers teacher knowledge
on student-generated responses.
MMDuet2~\citep{mmduet2} combines SFT and multi-turn RL
to adapt video MLLMs for proactive streaming interaction.
In contrast, supervised approaches such as
STaR~\citep{zelikman2022star} and
self-distillation~\citep{yang2024sdft}
use correctness-filtered or model-generated responses
to improve fine-tuning.
Finetuning with sampling~\citep{yuan2023scaling,karan2026finetuning}
further formalizes the selection of correct responses
close to the pretrained model distribution.
Building on this sampling-based fine-tuning framework,
we introduce VSFT, which adapts it to spoken audio-visual
interaction task verification and
reference-guided sampling.

\section{\framework{}: Spoken Query Multi-Turn Interaction}
\label{sec:conversation-data}

This section first formulates the \framework{} multi-turn interaction task (Section~\ref{sec:task}) and then describes the scalable synthesis pipeline used to construct \dataset{} (Section~\ref{sec:data-harness}) together with the internal \bench{} (Section~\ref{sec:dataset}).

\subsection{Task Formulation}
\label{sec:task}

We formulate spoken multi-turn interaction as a causal conversation task, in which a model responds to spoken user requests by grounding them in continuous audio-visual observations and accumulated dialogue history. This task is defined by two primary characteristics:

(i) \emph{Spoken requests in scene audio.} The user's request is embedded directly into the scene audio and paired with time-aligned visual observations. Request transcripts are retained exclusively for annotation and scoring, and are strictly withheld from the model input.

(ii) \emph{Interleaved multi-turn conversation.} New audio-visual segments and earlier model responses alternate in temporal order. Later requests can refer back to preceding observations or answers. At each turn, the model generates a text response based on the multimodal evidence available up to the current spoken request, conditioned on the preceding dialogue.

Let $x_i=(v_i,a_i)$ contain the visual observations $v_i$ and scene audio
$a_i$ of turn $i$, including its spoken request, and let $y_i$ be the
complete answer token sequence. Given the interleaved input
$p_i=[x_1,y_1,\ldots,x_{i-1},y_{i-1},x_i]$, the model predicts the
answer autoregressively:
\begin{equation}
  p_\theta(y_i\mid p_i)=\prod_{t=1}^{|y_i|}
  p_\theta(y_{i,t}\mid p_i,y_{i,<t}).
  \label{eq:prefix}
\end{equation}
Here $y_{i,t}$ is token $t$ of the current answer and $y_{i,<t}$ its
preceding tokens. Earlier requests are contained in $x_{<i}$ and their
answers in $y_{<i}$. These conversation prefixes and grounded answers
form the supervision

\begin{figure*}[t]
  \centering
  \includegraphics[width=\textwidth]{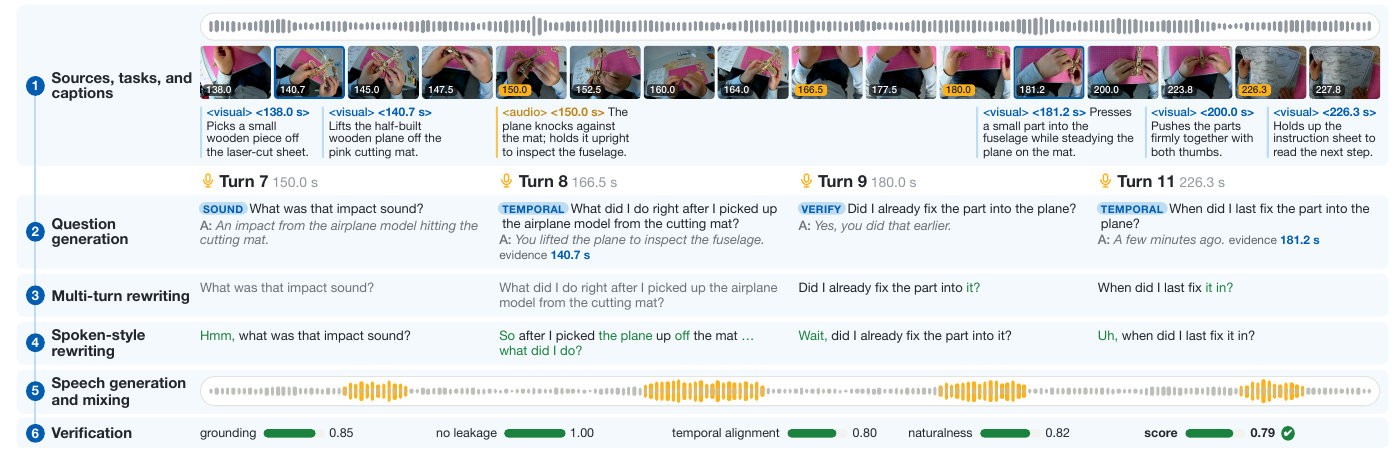}
    \caption{
    \textbf{Data synthesis from annotated video to realistic spoken conversation.}
    An Ego4D example illustrates how our six-step pipeline transforms video observations into temporally grounded, multi-turn spoken conversations.
    (1) Timestamped visual and audio captions provide scene evidence for
    (2) single-turn QA generation.
    (3) Questions are linked into history-dependent conversations, then
    (4) rewritten as natural spoken requests.
    (5) Context-matched voices and scene-aware audio mixing embed these requests into the original soundtrack, rather than presenting them as text.
    (6) Verification checks answer grounding and cross-turn consistency.
    }
  \label{fig:data-harness}
\end{figure*}

\subsection{Data Synthesis Pipeline}
\label{sec:data-harness}

Because real-world audio-visual datasets with spoken multi-turn interactions are exceedingly scarce, synthetic speech has become the standard training paradigm~\citep{omnimmi, xie2026aim}. However, existing methods typically rely on clean TTS clips or generic noise mixing, failing to capture the acoustic and conversational realities of the physical world. 
We therefore develop a systematic six-step pipeline to achieve superior \textbf{acoustic realism }and \textbf{conversational naturalness}. Figure~\ref{fig:data-harness} illustrates an example of one conversation progressing through these six steps.

\begin{figure*}[t]
  \centering
  \includegraphics[width=\textwidth]{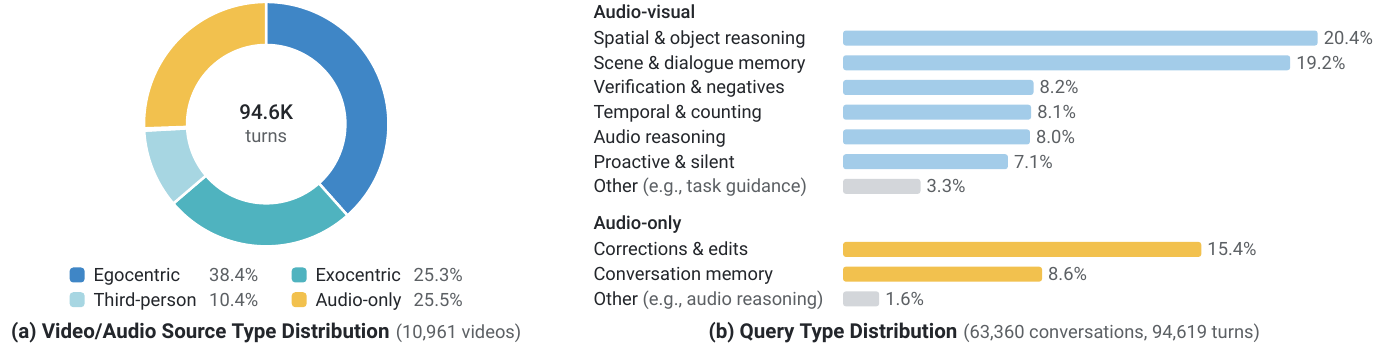}
\caption{
\textbf{Composition of \dataset{}.}
(a) We collect data from egocentric, exocentric, and third-person videos,
together with audio-only spoken conversations 
(b) The dataset contains 94.6K turns organized into 63.4K conversations. We generate diverse question type with cover both Audio-visual queries and audio only task. 
}
  \label{fig:data-composition}
\end{figure*}

\textbf{Basic Annotation} 
(1) We curate real-world videos and audio-only recordings from the collections summarized in Figure~\ref{fig:data-composition}(a). To simulate diverse human-agent interactions, these sources span egocentric, exocentric, and third-person perspectives. To construct foundational multimodal evidence, we extract native time-stamped annotations. Where sources lack dense descriptions, we follow EgoAVU \citep{egoavu} to generate timestamped captions for visual and audio event.
(2) To build conversations from the source videos, we first generate single-turn questions and answers (QA)using the captions from stage 1 clip~\citep{ego4d,egoexo4d}, or reuse existing QA annotations when available~\citep{egoavu}.
We then generated QA with LLM~\citep{gptoss} for diverse task types supported by its source annotations (Figure~\ref{fig:data-composition}b).
Each pair is also associated with a question
timestamp and record the evidence interval ending no later than that timestamp allowing us to verify the answer using observations available at the time of the question.

\noindent\textbf{Multi-turn Conversation Construction.}
(3) We organize verified single-turn QA pairs from the same video into conversations in chronological order, with each turn grounded in the audio-visual observations available at its question time and the preceding dialogue. To introduce dependencies across turns, an LLM~\citep{gptoss} rewrites subsequent questions as natural follow-ups, replacing or omitting entities, actions, and contextual details established in earlier turns. For example, ``What did I do right before I grabbed the cup?'' may be followed by ``And right before I closed the lid?'' The answers remain unchanged, while the rewritten questions rely on previous turns for interpretation. We verify the semantic consistency of these cross-turn references in Step~6.

\noindent\textbf{Realistic Spoken Query.}
Although synthetic speech has been widely adopted for training multimodal models, its realism remains an important challenge. In particular, we observe that directly converting formal, written questions into speech often produces stiff and unnatural utterances, even with modern TTS models. Realistic spoken interaction depends not only on what is said, but also on how it is expressed, who is speaking, and how the voice blends with the surrounding environment. We therefore introduce two complementary steps that improve conversational expression, speaker characteristics, and acoustic integration.
\textit{(4) Spoken-Style Rewriting.}
We use an instruction-tuned LLM~\citep{gptoss} to rewrite each question into a natural spoken request. Conditioned on the original question, answer, task type, and scene context, the model introduces conversational expressions, contractions, and occasional fillers or hesitations to reflect spontaneous human speech. We also vary the suggested speaking style and emotion to encourage diverse expressions rather than repetitive TTS-style phrasing. The rewriting preserves the original meaning, including entities, quantities, and temporal relations, while maintaining the participant's perspective and dependencies on earlier dialogue turns. Numbers and symbols are converted into pronounceable forms for subsequent synthesis.
\textit{(5) Speech Synthesis and Scene Mixing.}
We synthesize the rewritten requests using Qwen3-TTS-12Hz-1.7B-Base~\citep{qwen3tts}, with a consistent voice assigned to each video. To match the speaker characteristics, we prioritize reference speech from the same speaker or source video when available. Otherwise, we select a suitable voice from a diverse bank of 102 speaker recordings, matching the visible speaker's characteristics such as gender infered form the video frames.

To further match the acoustic environment, we calibrate the synthesized speech volume against the original scene audio. Specifically, we estimate the active speech level and the surrounding audio level within a 20-second window around each question time, adjusting the request gain to approximately 3\,dB above the local scene level within a bounded range. 
We then mix the speech into the original soundtrack using short fades, background ducking, and peak limiting, while discarding requests that overlap other inserted speech or exceed video boundaries. The resulting conversations retain the original environmental sounds, with user requests delivered exclusively through audio rather than text.
Our ablations confirm the benefits of these realism-oriented designs espatially for domain trasfer as detailed in \cref{sec:experiments}.

\noindent\textbf{Verification.} \label{sec:data-quality}
(6) In this stage, we score the quality of each generated item from different aspects, such as grounding, no leakage of future evidence, temporal alignment, and naturalness, and combine them into a weighted score. The aspect scores come from rule-based gates, cross-model answer verification, and the reliability of the annotation source, and low-scoring items are dropped. 
Appendix~\ref{app:data-verification} details all checks.

\vspace{-0.5em}
\subsection{Statistics}
\label{sec:dataset}
As shown in \cref{fig:data-composition}, \dataset{} contains 94,619 turns organized into 63,360 conversations in
two domains: audio-visual interaction over 10,961 source videos
(70,449 turns) and audio-only spoken conversation (24,170 turns).
The audio-visual domain spans egocentric (36,355 turns), exocentric
(23,965), and third-person (9,844) recordings (with scene overlap in \cite{egoexo4d}).
Appendix~\ref{app:data-statistics} lists the per-task and per-source detail.

\label{sec:benchmark}
We construct \bench{} using the same pipeline for in-domain evaluation, comprising 1,334 single-turn examples and 787 scored turns across 317 multi-turn conversations. The single-turn setting skips Step~3 to isolate spoken instruction following, while the multi-turn setting evaluates dialogue history dependence using the model's previous responses. In both settings, questions are delivered through causal audio-visual streams. Evaluation details are provided in Section~\ref{sec:experiments}.

\section{Adapting Omni-LLMs for Spoken Interaction Task}

\label{sec:method}

Although pretrained Omni-LLMs already achieve broad audio-visual understanding capabilities, but using these capabilities for spoken multi-turn interaction requires learning a different interaction behavior. Our goal is therefore to adapt how models interact with users, rather than relearn the multimodal knowledge they already possess. We achieve this through two complementary designs: (1) an \textbf{interleaved input format} that represents causal audio-visual conversations (Section~\ref{sec:interleaved-architecture}), and (2) Verified Sampling Fine-Tuning \textbf{(VSFT)} that adapts the model using verified responses from its own starting distribution (Section~\ref{sec:vsft}).

\begin{figure*}[!t]
  \centering
  \includegraphics[width=\textwidth]{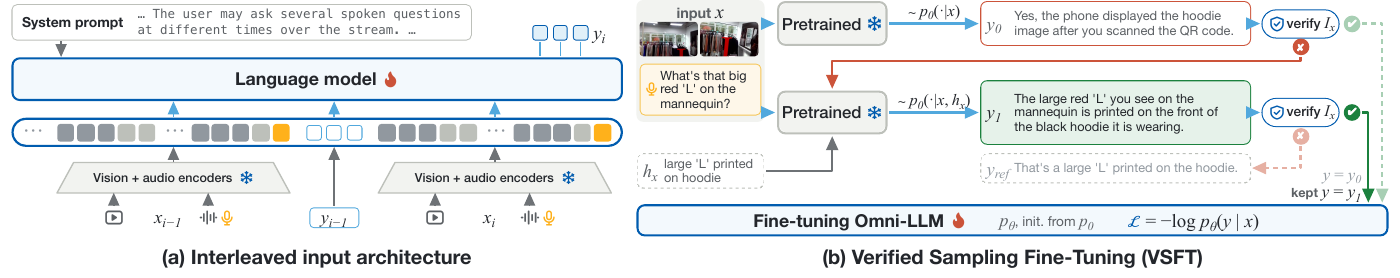}

    \caption{
    \textbf{Adapting pretrained Omni-LLMs for spoken multi-turn interaction in architecture and VSFT.}
    (a) The interleaved input architecture organizes audio-visual observations and dialogue responses in temporal order, enabling the model to answer spoken requests using the evolving scene and preceding conversation.
    (b) Verified Sampling Fine-Tuning (VSFT) aims to learn new interaction behaviors while retaining pretrained capabilities. Rather than relying exclusively on reference answers, VSFT constructs supervision from verified responses sampled from the starting model, favoring its existing response distribution. Reference-guided resampling and fallback provide supervision when the model cannot produce a correct response.
    }
  \label{fig:interleaved-training}
\end{figure*}
\subsection{Interleaved Input Architecture}
\label{sec:interleaved-architecture}

We adopt an interleaved multimodal input format, following the general approach of prior omni-modal models~\citep{qwen25omni,qwen3omni}, to represent spoken multi-turn interaction. Each conversation alternates between audio-visual observations and dialogue responses in temporal order. At turn $i$, the segment $x_i=(v_i,a_i)$ contains the newly available video and scene audio, including the current spoken request. The segment ends after the request, excluding future observations.

The model receives the interleaved prefix $p_i$ defined in Eq.~\ref{eq:prefix}, which combines the current observations with previous audio-visual segments and dialogue responses (Figure~\ref{fig:interleaved-training}a). This allows the model to answer spoken requests using both the evolving scene and preceding conversation. During training, earlier reference answers provide dialogue context, while only the current answer contributes to the loss. During evaluation, the model's own previous answers are carried forward.

A conversation with $N$ turns provides up to $N$ training prefixes. When a prefix exceeds the context budget, we retain the most recent complete turns while preserving temporal order and the current segment. Model-specific input configurations and chunking details are provided in Appendix~\ref{app:training-details}.

\subsection{Verified Sampling Fine-Tuning (VSFT)}
\label{sec:sdft}
\label{sec:vsft}

Our goal is to teach pretrained Omni-LLMs new interaction behaviors while retaining their existing multimodal capabilities. However, standard SFT learns from off-policy reference answers that may differ substantially from the starting model's response distribution, potentially introducing unnecessary behavioral shifts. Recent work on finetuning with sampling~\citep{karan2026finetuning} suggests an alternative: adapting the supervision distribution toward the starting model while preserving the information needed to learn the new task.

Following this principle, we introduce Verified Sampling Fine-Tuning (VSFT), which prioritizes correct responses sampled from the frozen starting model and uses reference information when additional supervision is needed. This combines model-native response generation with correctness verification while retaining the standard SFT objective.

For an interleaved input $x=p_i$ and reference answer $y_{\mathrm{ref}}$, standard SFT minimizes
\begin{equation}
  \mathcal{L}_{\mathrm{SFT}}
  =
  -\mathbb{E}_{(x,y_{\mathrm{ref}})\sim\mathcal{D}}
  \log p_\theta(y_{\mathrm{ref}}\mid x),
  \label{eq:sft}
\end{equation}
where $\mathcal{D}$ is the reference dataset. VSFT retains this objective but changes the distribution of training responses.

Let $p_0$ denote the frozen starting model. We first sample $y_0\sim p_0(\cdot\mid x)$ and accept it if a correctness verifier $I_x(y_0)=1$. If rejected, we sample another response $y_1\sim p_0(\cdot\mid x,h_x)$, where $h_x$ provides reference facts to guide generation. We retain $y_1$ if verified, and otherwise fall back to $y_{\mathrm{ref}}$ (Figure~\ref{fig:interleaved-training}b).

The resulting supervision distribution is
\begin{equation}
  \begin{aligned}
    p_{\mathrm{new}}(y\mid x)
    &= I_x(y)\bigl[p_0(y\mid x)
    +\alpha_x p_0(y\mid x,h_x)\bigr]\\
    &\quad +(1-Z_x)\,
    \mathbf{1}[y=y_{\mathrm{ref}}],
  \end{aligned}
  \label{eq:vsft-distribution}
\end{equation}
where $\alpha_x$ is the probability that the first response fails verification and $1-Z_x$ is the probability that both attempts fail. Appendix~\ref{app:vsft} provides the detailed sampling algorithm and distribution.

With the resulting dataset $\mathcal{D}_{\mathrm{VSFT}}$, we optimize the standard SFT loss:
\begin{equation}
  \mathcal{L}_{\mathrm{VSFT}}
  =
  -\mathbb{E}_{(x,y)\sim\mathcal{D}_{\mathrm{VSFT}}}
  \log p_\theta(y\mid x).
  \label{eq:vsft-loss}
\end{equation}

VSFT thus balances two sources of supervision: verified responses from the starting model that favor its existing response distribution, and reference-guided supervision for examples it cannot answer correctly. This allows us to learn the new interaction behavior without relying exclusively on off-policy reference answers. Section~\ref{sec:target-comparison} evaluates the resulting trade-off between interaction learning and retention of pretrained capabilities.

\begin{table*}[!t]
  \centering
  \small
  \newlength{\mainDeltaWidth}
  \settowidth{\mainDeltaWidth}{\gain{+29.24}}
  \newlength{\mainMarkWidth}
  \settowidth{\mainMarkWidth}{$^{*}$}
  \newcommand{\mainmetric}[3][]{%
    \mbox{#2%
      \makebox[\mainMarkWidth][l]{#1}%
      \hspace{1pt}%
      \makebox[\mainDeltaWidth][l]{#3}}%
  }
  \renewcommand{\arraystretch}{1.1}
  \setlength{\tabcolsep}{3pt}
  \caption{Results (\%) on external benchmarks and \bench{} (ST: single-turn, MT: multi-turn).
  Overall is the unweighted mean within each group; bold marks the highest score within each backbone.
  EgoConv is the conversation task of EgoWearBench~\citep{egowearbench2026}.
  Shaded rows indicate VSFT; small numbers show percentage-point changes from
  the pretrained model. $^{*}$ marks the Gemma EgoConv exception discussed
  in Section~\ref{sec:main-results}.}
  \label{tab:main-results}%
  \label{tab:streaming-results}%
  \begin{tabularx}{\linewidth}{l*{8}{R}}
    \toprule
    \tabhead & \multicolumn{5}{c}{\textbf{External Benchmarks}} & \multicolumn{3}{c}{\textbf{\bench{}}} \\
    \cmidrule(lr){2-6}\cmidrule(l){7-9}
    \tabhead \textbf{Setting}
      & \multicolumn{1}{c}{\textbf{Overall}}
      & \multicolumn{1}{c}{\textbf{QIVD}}
      & \multicolumn{1}{c}{\textbf{EgoConv}}
      & \multicolumn{1}{c}{\textbf{OmniMMI}}
      & \multicolumn{1}{c}{\textbf{AudioMC}}
      & \multicolumn{1}{c}{\textbf{Overall}}
      & \multicolumn{1}{c}{\textbf{ST}}
      & \multicolumn{1}{c}{\textbf{MT}} \\
    \midrule
    \tabgrouprow \tabgroup{9}{\textit{Qwen3-Omni-30B-A3B-Instruct}} \\
    Pretrained & \mainmetric{44.92}{} & \mainmetric{54.83}{} & \mainmetric{35.52}{} & \mainmetric{33.96}{} & \mainmetric{55.37}{}
      & \mainmetric{20.50}{} & \mainmetric{20.91}{} & \mainmetric{20.08}{} \\
    SFT & \mainmetric{44.95}{} & \mainmetric{56.45}{} & \mainmetric{38.96}{} & \mainmetric{29.64}{} & \mainmetric{54.73}{}
      & \mainmetric{\textbf{42.39}}{} & \mainmetric{\textbf{43.10}}{} & \mainmetric{41.68}{} \\
    \oursrow VSFT & \mainmetric{\textbf{50.41}}{\gain{+5.49}} & \mainmetric{\textbf{65.52}}{\gain{+10.69}} & \mainmetric{\textbf{43.06}}{\gain{+7.54}} & \mainmetric{\textbf{36.45}}{\gain{+2.49}} & \mainmetric{\textbf{56.60}}{\gain{+1.23}}
      & \mainmetric{42.24}{\gain{+21.74}} & \mainmetric{41.90}{\gain{+20.99}} & \mainmetric{\textbf{42.57}}{\gain{+22.49}} \\
    \addlinespace[2pt]
    \tabgrouprow \tabgroup{9}{\textit{Nemotron-3-Nano-Omni-30B-A3B}} \\
    Pretrained & \mainmetric{43.91}{} & \mainmetric{60.45}{} & \mainmetric{33.88}{} & \mainmetric{32.37}{} & \mainmetric{48.95}{}
      & \mainmetric{12.30}{} & \mainmetric{9.22}{} & \mainmetric{15.37}{} \\
    SFT & \mainmetric{47.01}{} & \mainmetric{64.41}{} & \mainmetric{41.00}{} & \mainmetric{\textbf{34.79}}{} & \mainmetric{47.84}{}
      & \mainmetric{\textbf{31.71}}{} & \mainmetric{38.38}{} & \mainmetric{\textbf{25.03}}{} \\
    \oursrow VSFT & \mainmetric{\textbf{48.12}}{\gain{+4.21}} & \mainmetric{\textbf{65.59}}{\gain{+5.14}} & \mainmetric{\textbf{42.02}}{\gain{+8.14}} & \mainmetric{34.56}{\gain{+2.19}} & \mainmetric{\textbf{50.29}}{\gain{+1.34}}
      & \mainmetric{31.68}{\gain{+19.38}} & \mainmetric{\textbf{38.46}}{\gain{+29.24}} & \mainmetric{24.90}{\gain{+9.53}} \\
    \addlinespace[2pt]
    \tabgrouprow \tabgroup{9}{\textit{Gemma-4-E4B-it}} \\
    Pretrained & \mainmetric{32.66}{} & \mainmetric{40.41}{} & \mainmetric{11.44}{} & \mainmetric{26.63}{} & \mainmetric{\textbf{52.16}}{}
      & \mainmetric{15.77}{} & \mainmetric{18.07}{} & \mainmetric{13.47}{} \\
    SFT & \mainmetric{37.49}{} & \mainmetric{40.59}{} & \mainmetric{\textbf{36.04}}{} & \mainmetric{24.08}{} & \mainmetric{49.24}{}
      & \mainmetric{\textbf{31.54}}{} & \mainmetric{33.73}{} & \mainmetric{\textbf{29.35}}{} \\
    \oursrow VSFT & \mainmetric{\textbf{38.36}}{\gain{+5.70}} & \mainmetric{\textbf{44.86}}{\gain{+4.45}} & \mainmetric[$^{*}$]{28.83}{\gain{+17.39}} & \mainmetric{\textbf{27.57}}{\gain{+0.94}} & \mainmetric{\textbf{52.16}}{{\scriptsize 0.00}}
      & \mainmetric{30.77}{\gain{+15.00}} & \mainmetric{\textbf{34.48}}{\gain{+16.41}} & \mainmetric{27.06}{\gain{+13.59}} \\
    \bottomrule
  \end{tabularx}
\end{table*}

\begin{table*}[t]
  \centering
  \footnotesize
  \begin{minipage}[t]{0.625\textwidth}
    \centering
    \setlength{\tabcolsep}{2pt}
    \caption{Comparison of supervision strategies on
    Qwen3-Omni-30B-A3B-Instruct (\%). All methods use the same
    training dataset. OS-ST and OS-MT denote single-turn and multi-turn
    \bench{}. Bold indicates the highest score in each column.}
    \label{tab:target-comparison}
    \begin{tabular}{lcccccc}
      \toprule
      \tabhead \textbf{Training setting} & \textbf{QIVD} & \textbf{EgoConv} & \textbf{OmniMMI} & \textbf{AudioMC} & \textbf{OS-ST} & \textbf{OS-MT} \\
      \midrule
      Pretrained & 54.83 & 35.52 & 33.96 & 55.37 & 20.91 & 20.08 \\
      \midrule
      SFT, reference answers & 56.45 & 38.96 & 29.64 & 54.73 & 43.10 & 41.68 \\
      SFT, text-model rewrites & 58.03 & 40.43 & 30.24 & 54.91 & \best{43.55} & 40.41 \\
      \oursrow VSFT & \best{65.52} & \best{43.06} & \best{36.45} & \best{56.60} & 41.90 & \best{42.57} \\
      \bottomrule
    \end{tabular}
  \end{minipage}\hfill
 \begin{minipage}[t]{0.35\textwidth}
  \centering
  \setlength{\tabcolsep}{4pt}
  \renewcommand{\arraystretch}{1.65}

  \caption{Data-pipeline comparisons on Qwen3-Omni-30B-A3B-Instruct, as
  percentage-point changes from each component's baseline.}
  \label{tab:data-ablation}

  \vspace{\baselineskip} %

  \begin{tabularx}{\linewidth}{lRR}
    \toprule
    \tabhead \textbf{Pipeline Stage}
      & \textbf{QIVD} & \textbf{OmniMMI} \\
    \midrule
    Spoken-style rewriting & +0.55 & +0.77 \\
    Context-matched voices & +1.72 & +1.78 \\
    \bottomrule
  \end{tabularx}
\end{minipage}
\end{table*}

\section{Experiments}
\label{sec:experiments}
We evaluate whether pretrained Omni-LLMs can acquire spoken multi-turn
interaction capabilities that transfer across modality configurations
while retaining their existing multimodal capabilities.
Our experiments examine in-domain interaction, external transfer,
and the effects of supervision and data synthesis.

\subsection{Experimental Setup}
\label{sec:setup}

\noindent\textbf{Models and training.}
We fine-tune Qwen3-Omni-Instruct~\citep{qwen3omni},
Nemotron-3-Nano-Omni-Instruct~\citep{nemotron3omni}, and
Gemma-4-E4B-it~\citep{gemma4} with LoRA~\citep{hu2022lora}
on interleaved inputs (Section~\ref{sec:interleaved-architecture}).
Only the current-turn answer contributes to the training loss;
preceding observations and dialogue provide context.
Reference-answer SFT uses the original answers, while VSFT uses
verified responses sampled from the frozen starting model, with
reference-guided resampling and fallback (Section~\ref{sec:sdft}).
Training mixtures and adapter configurations are detailed in
Appendix~\ref{app:training-details}.

\noindent\textbf{Benchmarks and evaluation.}
\bench{} evaluates spoken single-turn (ST) and multi-turn (MT)
interaction over causal audio-visual streams.
To assess transfer across modality configurations, we evaluate on
spoken audio-visual QA with human-recorded questions (QIVD)~\citep{qivd},
video-text conversation (EgoConv)~\citep{egowearbench2026},
streaming multimodal interaction (OmniMMI)~\citep{omnimmi}, and
audio-only conversation (AudioMC)~\citep{audiomc}.
For multi-turn evaluation, earlier model responses form the history in
\bench{}, EgoConv, and OmniMMI; AudioMC uses fixed reference history.
We use gpt-oss-20B~\citep{gptoss} for grading and report accuracy
on \bench{}, QIVD, and EgoConv, pooled correctness on OmniMMI,
and criterion pass rate on AudioMC.
Generation and scoring settings are fixed within each pretrained/adapted
pair. Further details appear in Appendix~\ref{app:evaluation-details}.

\vspace{-0.5em}
\subsection{Main Results}
\label{sec:main-results}
\label{sec:ood-transfer}

\begin{figure*}[h]
  \centering
  \includegraphics[width=\textwidth]{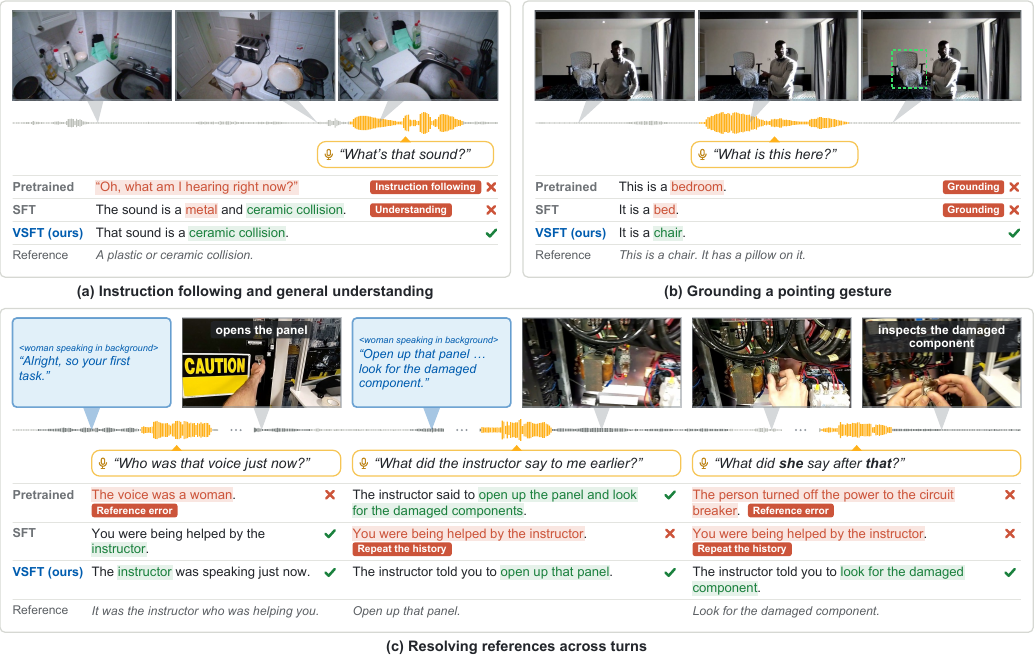}
  \caption{\textbf{Qualitative comparison of pretrained and adapted Omni-LLMs.}
  Spoken questions (yellow) are embedded in scene audio; red and green
  indicate incorrect and correct responses, respectively.
  (a)~The pretrained model repeats a spoken question rather than answering it,
  while SFT misidentifies the sound.
  (b)~VSFT identifies the object indicated by the spoken reference and pointing gesture.
  (c)~VSFT resolves references to earlier dialogue and subsequent actions
  across multiple turns.}
  \label{fig:qualitative}
\end{figure*}

\noindent\textbf{Generalization across interaction modalities.}
VSFT achieves the highest external Overall within each backbone
(Table~\ref{tab:main-results}). Improvements over the pretrained
models extend to spoken audio-visual QA (QIVD), video-text conversation
(EgoConv), and streaming interaction (OmniMMI), while preserving or
improving performance on audio-only conversation (AudioMC).
Compared with reference-answer SFT, VSFT also achieves higher external
Overall scores across all three backbones.
An exception is Gemma on EgoConv, where VSFT underperforms SFT.
Gemma's low pretrained performance suggests that preserving
its original response distribution offers limited benefits
in domains where the model is already weak.

\noindent\textbf{In-domain interaction learning.}
\label{sec:streaming-results}
Across the three backbones, VSFT improves single-turn \bench{}
accuracy by 16.4--29.2 percentage points and multi-turn accuracy by
9.5--22.5 points over the pretrained models
(Table~\ref{tab:main-results}).
Figure~\ref{fig:qualitative} illustrates spoken instruction following,
visual grounding, and cross-turn reference resolution.
Together with the external results, these findings show that the
adapted models acquire spoken interaction capabilities that extend
beyond the training benchmark.

\noindent\textbf{Further post-training.}
We also evaluate GRPO~\citep{shao2024deepseekmath} and
OPD~\citep{agarwal2024onpolicy} as additional post-training
strategies. While these methods encourage more detailed responses,
their improvements on external benchmarks are at most 1.3
percentage points, smaller than the gains from VSFT over the
pretrained models. This suggests that further optimization
offers limited benefits when the main challenges lie in
understanding spoken instructions and grounding responses
in the relevant audio-visual context
(Appendix~\ref{sec:further-posttraining}).

\vspace{-0.5em}
\subsection{Effect of Supervision Strategies}
\label{sec:target-comparison}
Table~\ref{tab:target-comparison} compares VSFT with reference-answer
SFT and text-based answer rewriting on Qwen3-Omni using the same
training dataset. The rewriting baseline generates alternative answers
from the references and applies the same correctness check as VSFT.
All three methods substantially improve in-domain spoken interaction,
but their external transfer differs.
Reference-answer SFT and text-based rewriting reduce pretrained scores
on OmniMMI and AudioMC, whereas VSFT improves both.
Compared with reference-answer SFT, VSFT achieves gains of
9.1, 4.1, 6.8, and 1.9 percentage points on QIVD, EgoConv,
OmniMMI, and AudioMC, respectively, while maintaining comparable
in-domain accuracy.
VSFT also outperforms text-based rewriting across all four external
benchmarks.
These results support the value of verified model-generated supervision
for transferring interaction capabilities across modality.

\subsection{Effects of Synthesized Speech Realism}
\label{sec:data-ablations}

We evaluate two components of the synthesis pipeline designed to make
spoken requests more natural: spoken-style rewriting (Step~4) and
context-matched voices (Step~5).
The first baseline synthesizes the original written questions without
rewriting; the second assigns random voices from the same reference
bank. Each comparison otherwise uses the same training data and schedule.
We evaluate on the external QIVD and OmniMMI benchmarks
(Table~\ref{tab:data-ablation}). Spoken-style rewriting improves
performance by 0.55 and 0.77 percentage points, respectively,
while context-matched voices provide gains of 1.72 and 1.78 points.
These results indicate that the speech synthesis choices can improve
transfer to external audio-visual interaction settings.
\vspace{-0.5em}

\section{Conclusion}
\label{sec:conclusion}
\vspace{-0.5em}

We introduced \framework{} to adapt pretrained Omni-LLMs
for spoken multi-turn interaction over audio-visual streams.
To support this setting, we developed \dataset{}, a large-scale
dataset of grounded spoken conversations, and an interleaved
input format that integrates evolving observations with dialogue history.
We further proposed VSFT to learn new interaction behaviors
while retaining pretrained multimodal capabilities.
Experiments across three Omni-LLM backbones demonstrate substantial
improvements in spoken interaction and generalization to
external benchmarks with diverse modality configurations.
On Qwen3-Omni, multi-turn accuracy increases from 20.1\% to
42.6\%, with consistent gains across external interaction benchmarks.
Controlled comparisons further show that VSFT and realist data generate both important to achieves stronger
transfering abiality.

\clearpage
\newpage
\bibliographystyle{assets/plainnat}
\bibliography{paper}

\clearpage
\newpage
\beginappendix
\section*{Appendix Contents}
\begin{itemize}
  \item \hyperref[app:query-diagnostic]{\ref*{app:query-diagnostic}\quad Matched-Query Diagnostic}
  \item \hyperref[app:data-statistics]{\ref*{app:data-statistics}\quad Dataset Statistics}
  \item \hyperref[app:training-details]{\ref*{app:training-details}\quad Training Details}
  \begin{itemize}
    \item \hyperref[app:vsft]{\ref*{app:vsft}\quad Verified Sampling Supervision}
    \item \hyperref[app:input-configuration]{\ref*{app:input-configuration}\quad Model-Specific Input Configuration}
    \item \hyperref[sec:further-posttraining]{\ref*{sec:further-posttraining}\quad Further Post-Training}
    \item \hyperref[app:data-verification]{\ref*{app:data-verification}\quad Data Verification}
  \end{itemize}
  \item \hyperref[app:evaluation-details]{\ref*{app:evaluation-details}\quad Evaluation Details}
\end{itemize}

\section{Matched-Query Diagnostic}
\label{app:query-diagnostic}

\paragraph{Benchmarks and models.}
We use question-answering examples from Daily-Omni, WorldSense, and
XModBench \citep{dailyomni,worldsense,xmodbench}. The same items are used
for all model configurations within each benchmark. The pretrained
models are Qwen2.5-Omni-3B and -7B, Qwen3-Omni-30B-A3B-Instruct,
Nemotron-3-Nano-Omni, and Gemma-4-E4B-it.

\paragraph{Matched conditions.}
Each item has media context, a question $q_i$, and a reference answer
$y_i$. The text condition supplies $q_i$ alongside the media. The spoken
condition realizes the same question in speech and includes it in the
audio track, withholding the transcript from the model. Answer choices
and any associated media remain identical in both conditions.
Each pair uses the same pretrained checkpoint, media observations,
reference answer, answer-format instructions, and decoding settings.
Reasoning settings are fixed within each model configuration.

\paragraph{Question realization and scoring.}
The spoken query is synthesized from the original question text and
appended to the audio after the scene context. For video items, both
conditions use the same padded timeline; the text condition has silence
during the spoken-question interval. The original scene audio is preserved.
We apply each benchmark's answer-accuracy evaluation to both conditions
and retain item-level predictions. The reported change is
$\Delta A=A_{\mathrm{text}}-A_{\mathrm{spoken}}$, in percentage points.
Table~\ref{tab:query-format-comparison} gives the paired accuracies.
Each benchmark contributes 300 items, and every item is evaluated under
both conditions. Spoken questions are synthesized with Qwen3-TTS~\citep{qwen3tts} in a
single cloned voice and verified with Whisper large-v3 turbo~\citep{whisper}; takes whose
word error rate after Whisper's English normalizer exceeds 15\% are
re-synthesized with a new seed, up to five attempts, keeping the take with
the lowest word error rate. Video items keep
the original scene audio and hold the last frame through the padded
interval. Visual sampling and the timeline are matched; the query is
supplied through text or audio according to the condition. All
models decode greedily with up to 256 new tokens. Answers are scored by matching the chosen
option to the reference; responses that the deterministic parser cannot
map are mapped to an option by a gpt-oss-20B grader~\citep{gptoss}, and unmapped
responses count as incorrect. Significance uses an exact McNemar test on
the paired predictions.
\begin{table*}[t]
  \centering
  \small
  \setlength{\tabcolsep}{3pt}
  \caption{Text versus spoken queries on 300 paired items per benchmark
  (\%). Each pair uses the same questions, media
  observations, reference answers, model checkpoint, decoding, and answer
  scorer. XModBench uses its audio-to-text subset.}
  \label{tab:query-format-comparison}
  \begin{tabular}{lrrrrrr}
    \toprule
    \tabhead & \multicolumn{2}{c}{\textbf{Daily-Omni}}
    & \multicolumn{2}{c}{\textbf{WorldSense}}
    & \multicolumn{2}{c}{\textbf{XModBench}} \\
    \cmidrule(lr){2-3}\cmidrule(lr){4-5}\cmidrule(lr){6-7}
    \tabhead \textbf{Model} & \textbf{Text} & \textbf{Spoken}
    & \textbf{Text} & \textbf{Spoken}
    & \textbf{Text} & \textbf{Spoken} \\
    \midrule
    Qwen2.5-Omni-3B & 62.0 & 55.3 & 46.3 & 43.7 & 67.3 & 66.0 \\
    Qwen2.5-Omni-7B & 63.7 & 63.3 & 43.0 & 41.7 & 68.7 & 67.0 \\
    Qwen3-Omni-30B-A3B-Instruct & 71.3 & 73.7 & 54.0 & 53.0 & 70.7 & 69.7 \\
    Nemotron-3-Nano-Omni & 79.0 & 67.7 & 55.7 & 52.7 & 63.3 & 62.7 \\
    Gemma-4-E4B-it & 62.7 & 47.7 & 42.7 & 39.3 & 48.7 & 49.0 \\
    \bottomrule
  \end{tabular}
\end{table*}

\section{Dataset Statistics}
\label{app:data-statistics}
Tables~\ref{tab:task-statistics} and~\ref{tab:video-sources} give the per-task and
per-source counts summarized in Figure~\ref{fig:data-composition}.

\begin{table}[t]
  \centering
  \small
  \caption{Task coverage of \dataset{} before turn-prefix expansion.
  Generation metadata distinguishes answering spoken requests from
  proactive guidance and staying silent at annotated times. Ego-Exo4D
  contributes the proactive and silent examples. The reported post-training
  study uses request-answering turns to learn the target interaction.}
  \label{tab:task-statistics}
  \begin{tabular}{lrr}
    \toprule
    \tabhead \textbf{Interaction task} & \textbf{Turns} & \textbf{Share (\%)} \\
    \midrule
    \tabgrouprow \tabgroup{3}{Audio-visual interaction} \\
    \quad\textit{Answering spoken requests} & & \\
    \qquad Spatial and object reasoning & 19,331 & 20.43 \\
    \qquad Scene and dialogue memory & 18,212 & 19.25 \\
    \qquad Verification and negative cases & 7,760 & 8.20 \\
    \qquad Audio reasoning & 7,614 & 8.05 \\
    \qquad Temporal reasoning & 4,132 & 4.37 \\
    \qquad Counting & 3,529 & 3.73 \\
    \qquad Task guidance & 2,422 & 2.56 \\
    \qquad Scene description & 733 & 0.77 \\
    \quad\textit{Proactive and silent turns} & & \\
    \qquad Proactive guidance & 3,204 & 3.39 \\
    \qquad Staying silent & 3,512 & 3.71 \\
    \tabgrouprow \tabgroup{3}{Audio interaction} \\
    \quad Corrections and edits & 14,593 & 15.42 \\
    \quad Conversation memory & 8,105 & 8.57 \\
    \quad Audio reasoning & 1,173 & 1.24 \\
    \quad General assistance & 299 & 0.32 \\
    \midrule
    \tabtotal \textbf{Total} & \textbf{94,619} & \textbf{100.00} \\
    \bottomrule
  \end{tabular}
\end{table}

\begin{table}[t]
  \centering
  \small
  \caption{Video sources for \dataset{}. Counts refer to source recordings
  and curated conversations before turn-prefix expansion. Ego-Exo4D ego and
  exo rows are separate camera streams of overlapping takes. View: E =
  egocentric, X = exocentric, T = third-person, A = audio only.
  $^{\ddagger}$Ego4D clips used for questions about added ambient sounds
  (173 turns) and for replay video QA (112 turns); the statistics in
  Section~\ref{sec:dataset} do not assign them to a view. $^{\dagger}$Conversations written by an
  LLM and voiced with Qwen3-TTS~\citep{qwen3tts}; 299 turns extend
  dialogues from OpenAssistant Conversations
  (OASST2)~\citep{kopf2023openassistant}.}
  \label{tab:video-sources}
  \begin{tabular}{llrrr}
    \toprule
    \tabhead \textbf{Source} & \textbf{View} & \textbf{Videos} & \textbf{Conv.} & \textbf{Turns} \\
    \midrule
    \tabgrouprow \tabgroup{5}{Audio-visual interaction} \\
    CaptainCook4D \citep{captaincook4d} & E & 300 & 303 & 1,729 \\
    Ego4D \citep{ego4d} & E & 3,299 & 3,226 & 4,797 \\
    Ego4D \citep{ego4d}$^{\ddagger}$ & -- & 212 & 285 & 285 \\
    Ego-Exo4D \citep{egoexo4d} & E & 2,548 & 23,160 & 27,979 \\
    Ego-Exo4D \citep{egoexo4d} & X & 2,282 & 20,446 & 23,965 \\
    HD-EPIC \citep{hdepic} & E & 37 & 37 & 556 \\
    HoloAssist \citep{holoassist} & E & 313 & 332 & 1,294 \\
    Perception Test \citep{perceptiontest} & T & 1,942 & 8,043 & 9,529 \\
    AMI \citep{ami} & T & 28 & 315 & 315 \\
    \tabgrouprow \tabgroup{5}{Audio interaction} \\
    Synthetic spoken dialogues$^{\dagger}$ & A & -- & 7,213 & 24,170 \\
    \midrule
    \tabtotal \textbf{Total} & & \textbf{10,961} & \textbf{63,360} & \textbf{94,619} \\
    \bottomrule
  \end{tabular}
\end{table}

\section{Training Details}
\label{app:training-details}

\subsection{Verified Sampling Supervision}
\label{app:vsft}

Algorithm~\ref{alg:vsft} gives the target construction used by VSFT.
The starting model $p_0$ remains fixed during corpus construction.
For each input, reference facts $h_x$ are fixed, and the guided response
is a fresh sample conditioned on $x$ and $h_x$. Both responses use the
same correctness verifier. The student receives the original input $x$.

\begin{algorithm}[t]
  \caption{Verified Sampling Supervision}
  \label{alg:vsft}
  \small
  \begin{algorithmic}[1]
    \Require Frozen model $p_0$; reference dataset $\mathcal{D}$
    \Require Reference facts $h_x$; correctness verifier $I_x$
    \Ensure Fine-tuned model $p_\theta$
    \State $\mathcal{D}_{\mathrm{VSFT}}\gets\varnothing$
    \For{each $(x,y_{\mathrm{ref}})\in\mathcal{D}$}
      \State Sample $y_0\sim p_0(\cdot\mid x)$
      \If{$I_x(y_0)=1$}
        \State $y\gets y_0$
      \Else
        \State Sample $y_1\sim p_0(\cdot\mid x,h_x)$
        \If{$I_x(y_1)=1$}
          \State $y\gets y_1$
        \Else
          \State $y\gets y_{\mathrm{ref}}$ \Comment{reference fallback}
        \EndIf
      \EndIf
      \State Add $(x,y)$ to $\mathcal{D}_{\mathrm{VSFT}}$
    \EndFor
    \State Initialize $p_\theta$ from $p_0$
    \State Fine-tune on $\mathcal{D}_{\mathrm{VSFT}}$ using
    \Statex \hspace{\algorithmicindent}Eq.~\ref{eq:vsft-loss}
  \end{algorithmic}
\end{algorithm}

Without the fallback, i.e., discarding an input whose two responses both
fail, the probability of retaining an input is
\begin{equation}
  \begin{aligned}
    Z_x &= 1-\alpha_x+\alpha_x\beta_x,\\
    \beta_x &=
    \mathbb{E}_{y\sim p_0(\cdot\mid x,h_x)}[I_x(y)].
  \end{aligned}
  \label{eq:vsft-retention}
\end{equation}
Conditioned on retention in the discard variant, for $Z_x>0$, the
response distribution is
\begin{equation}
  \begin{aligned}
    p_{\mathrm{new}}(y\mid x)
    &= \frac{I_x(y)}{Z_x}\bigl[p_0(y\mid x)\\
    &\qquad+\alpha_xp_0(y\mid x,h_x)\bigr].
  \end{aligned}
\end{equation}
Writing $\mathcal{D}_X$ for the original input distribution, the retained
input distribution is
\begin{equation}
  \mathcal{D}_{\mathrm{VSFT}}(x)
  =\frac{\mathcal{D}_X(x)Z_x}
  {\mathbb{E}_{u\sim\mathcal{D}_X}[Z_u]}.
  \label{eq:vsft-input-distribution}
\end{equation}
With the reference fallback used in our main runs, every input is retained
and the remaining probability $1-Z_x$ is assigned to $y_{\mathrm{ref}}$,
giving Eq.~\ref{eq:vsft-distribution}; the input distribution then equals
$\mathcal{D}_X$. In both cases the training objective in
Eq.~\ref{eq:vsft-loss} uses the constructed pairs, with reference facts
excluded from the student input.

Table~\ref{tab:vsft-fallback} compares the two variants on a shared mixture
of spoken QA, Perception Test, multi-turn video, and audio-only
conversation inputs for each backbone. With the fallback, each backbone
trains on 25,709 examples; discarding failed inputs leaves 20,627, with each
source capped to the smallest count across backbones. The fallback raises
single-turn \bench{} accuracy by 3.07 to 5.02 points, and the external
benchmarks change by at most 2.25 points.

\begin{table*}[t]
  \centering
  \small
  \setlength{\tabcolsep}{4pt}
  \caption{Reference fallback versus discarding inputs whose two responses
  both fail verification (\%). The fallback trains on 25,709 examples per
  backbone and the discard variant on 20,627. OS-ST and OS-MT denote
  single-turn and multi-turn \bench{}.}
  \label{tab:vsft-fallback}
  \begin{tabular}{llcccccc}
    \toprule
    \tabhead \textbf{Backbone} & \textbf{Failed inputs} & \textbf{QIVD} & \textbf{EgoConv} & \textbf{OmniMMI} & \textbf{AudioMC} & \textbf{OS-ST} & \textbf{OS-MT} \\
    \midrule
    Qwen3-Omni-30B-A3B & Discard & 64.93 & 43.31 & 35.74 & 55.90 & 35.16 & 32.78 \\
     & Reference & 64.66 & 43.69 & 36.39 & 55.26 & 40.18 & 38.63 \\
    \midrule
    Nemotron-3-Nano-Omni & Discard & 63.55 & 40.97 & 35.21 & 49.12 & 38.16 & 26.18 \\
     & Reference & 62.83 & 42.20 & 34.08 & 49.30 & 41.23 & 31.00 \\
    \midrule
    Gemma-4-E4B-it & Discard & 43.72 & 22.88 & 27.75 & 52.80 & 33.21 & 27.19 \\
     & Reference & 45.97 & 24.08 & 27.81 & 51.46 & 36.81 & 29.73 \\
    \bottomrule
  \end{tabular}
\end{table*}

\paragraph{Reference-guided second draw.}
The second draw of VSFT (Section~\ref{sec:sdft}) re-answers inputs whose
first response fails verification, conditioning on the reference facts.
On Qwen3-Omni's spoken-QA and video-QA prompts, it raises the share of
model-generated targets from 28\% to 70\%.

\subsection{Model-Specific Input Configuration}
\label{app:input-configuration}

All backbones receive the interleaved prefix of
Section~\ref{sec:interleaved-architecture}, with video sampled at 2 frames per
second and at most 45 frames per segment. Training and evaluation use the same
frame sampling and audio handling. Table~\ref{tab:input-configuration} lists
how each backbone receives the scene audio, which carries the spoken request.
Qwen3-Omni and Qwen2.5-Omni read the audio track of the video clip. Nemotron
uses its native audio-in-video input, and its training inputs are built to
match its inference inputs token for token. Gemma-4 has no audio-in-video
input, so the audio track is passed as separate audio inputs of at most
30 seconds each: its processor keeps only the first 30 seconds of an audio
input, and the spoken request comes at the end of the segment.

\begin{table}[t]
  \centering
  \small
  \setlength{\tabcolsep}{4pt}
  \caption{Model-specific input configuration. All backbones sample video at
  2 fps with at most 45 frames per segment.}
  \label{tab:input-configuration}
  \begin{tabular}{p{0.25\linewidth}p{0.31\linewidth}p{0.34\linewidth}}
    \toprule
    \tabhead \textbf{Backbone} & \textbf{Video frames} & \textbf{Scene audio and spoken request} \\
    \midrule
    Qwen3-Omni, Qwen2.5-Omni & 25,088--100,352 pixels per frame & Audio track of the video clip \\
    Nemotron-3-Nano-Omni & Native resolution, 1,024 patches per frame, two-frame tubelets & Native audio-in-video input (16\,kHz mono track) \\
    Gemma-4-E4B-it & Processor default & Separate audio inputs of at most 30\,s (16\,kHz mono track) \\
    \bottomrule
  \end{tabular}
\end{table}

\subsection{Further Post-Training}
\label{sec:further-posttraining}

\paragraph{Initialization.}
OPD and GRPO start from each backbone's VSFT model in
Table~\ref{tab:main-results} and retain its adapters. For each backbone and
method, we report the cycle with the highest mean over the four external
benchmarks.

\paragraph{Reinforcement learning.}
GRPO \citep{shao2024deepseekmath} samples a group of answers for each
training input and normalizes their rewards within the group. Rewards come
from rule-based checks for closed-form questions, rubric satisfaction for
rubric questions, and reference-anchored answer quality judged by an LLM
for the rest. A KL term to the VSFT adapter keeps the policy close to its
initialization. Table~\ref{tab:further-posttraining} lists the results.

\paragraph{On-policy distillation.}
OPD \citep{agarwal2024onpolicy} supervises answers sampled from the VSFT
student with token-level log-probabilities from teacher, Qwen3-Omni-Thinking with reasoning disabled. When the student's tokenizer
differs from the teacher's, teacher log-probabilities are mapped to student
tokens over shared character spans. A KL term keeps the student close to
the VSFT adapter (Table~\ref{tab:further-posttraining}).
Table~\ref{tab:further-posttraining} lists the results.

\begin{table*}[t]
  \centering
  \small
  \setlength{\tabcolsep}{4pt}
  \caption{Further post-training from VSFT (\%). OPD and GRPO continue training
  each backbone's VSFT model in Table~\ref{tab:main-results}. Each row reports the
  cycle with the highest mean over the four external benchmarks. OS-ST and OS-MT
  denote single-turn and multi-turn \bench{}. Bold marks the highest score within
  each backbone.}
  \label{tab:further-posttraining}
  \begin{tabular}{lcccccc}
    \toprule
    \tabhead \textbf{Training setting} & \textbf{QIVD} & \textbf{EgoConv} & \textbf{OmniMMI} & \textbf{AudioMC} & \textbf{OS-ST} & \textbf{OS-MT} \\
    \midrule
    \tabgrouprow \multicolumn{7}{l}{\textit{Qwen3-Omni-30B-A3B}} \\
    VSFT & 65.52 & 43.06 & 36.45 & 56.60 & 41.90 & 42.57 \\
    VSFT + OPD & 65.59 & 41.56 & \best{37.57} & 57.59 & \best{42.43} & 39.90 \\
    VSFT + GRPO & \best{65.79} & \best{43.53} & 36.15 & \best{57.71} & 41.30 & \best{42.69} \\
    \midrule
    \tabgrouprow \multicolumn{7}{l}{\textit{Nemotron-3-Nano-Omni}} \\
    VSFT & 65.59 & 42.02 & 34.56 & 50.29 & 38.46 & 24.90 \\
    VSFT + OPD & 64.48 & 41.74 & 35.44 & \best{51.58} & 36.13 & 27.32 \\
    VSFT + GRPO & \best{66.21} & \best{43.08} & \best{35.74} & 51.46 & \best{40.40} & \best{28.97} \\
    \midrule
    \tabgrouprow \multicolumn{7}{l}{\textit{Gemma-4-E4B-it}} \\
    VSFT & \best{44.86} & 28.83 & \best{27.57} & 52.16 & 34.48 & 27.06 \\
    VSFT + OPD & 44.24 & 28.95 & 25.62 & 53.04 & 34.63 & \best{29.22} \\
    VSFT + GRPO & 44.72 & \best{31.78} & 26.92 & \best{55.02} & \best{35.01} & 28.97 \\
    \bottomrule
  \end{tabular}
\end{table*}

\subsection{Data Verification}
\label{app:data-verification}

Table~\ref{tab:data-verification} lists the checks applied while building
\dataset{}. Checks marked as later components apply to the components built
after the first release (the Ego-Exo4D, multi-turn video, and fully spoken
collections).

\paragraph{Filtering procedure.}
Checks are applied at each stage of the pipeline in
Section~\ref{sec:data-harness}, and an item that fails a check is removed
rather than repaired at evaluation time. The one exception is spoken
rewriting: a rewrite that fails its check is replaced by the original
question. Rule-based checks enforce the invariants that evaluation depends
on: evidence must end before the question time, inserted requests must lie
inside the video, be fully contained in their clip, and stay at least
0.25\,s away from other requests, and training and evaluation must not
share a source video. Model-based checks cover what rules cannot express.
gpt-oss-20B re-answers each generated question from the captions, and the
question is kept only if the two answers agree. In multi-turn video
conversations, every turn is re-answered from the source facts and the
earlier dialogue, and turns whose answers disagree are dropped. For
Ego-Exo4D, a vision-language model checks frames against the answer.
The aspect scores from these checks are combined with a prior on the
reliability of the annotation source into one weighted quality score (Step~6
in Section~\ref{sec:data-quality}). Items scoring at least 0.85 form the gold
tier and items scoring at least 0.75 the silver tier. Items scoring between
0.65 and 0.75 are kept for training only, and lower-scoring items are
dropped.

\begin{table*}[t]
  \centering
  \small
  \setlength{\tabcolsep}{4pt}
  \caption{Data verification checks.}
  \label{tab:data-verification}
  \begin{tabular}{p{0.20\textwidth}p{0.50\textwidth}p{0.22\textwidth}}
    \toprule
    \tabhead \textbf{Stage} & \textbf{Check} & \textbf{Method} \\
    \midrule
    QA generation & No evidence after the question time; proactive and silent windows; duplicate removal & Rule \\
     & Weighted quality score over grounding, temporal alignment, decision correctness, answer uniqueness, modality necessity, taxonomy, naturalness, source reliability, no leakage, and diversity; items are tiered by score (gold $\geq$0.85, silver $\geq$0.75, training-only $\geq$0.65) and the rest dropped & Rule + LLM verification + source priors \\
     & Generated questions are re-answered from the captions and kept only if the answers agree & LLM (gpt-oss-20B) \\
    Conversations & Follow-up rewrites accepted, fixed, or dropped; banned back-references, numbers, and before/after relations checked & LLM + rule \\
     & Multi-turn video conversations: every turn re-answered from the facts and earlier dialogue; disagreeing turns dropped & LLM (gpt-oss-20B) \\
    Spoken rewriting & Language, quoted speech, and required fields preserved, otherwise the original question is kept; meaning equivalence (later components) & Rule; LLM \\
    Speech and mixing & Request inside the video, no overlap with other requests (0.25\,s margin), clip contains the whole request & Rule \\
     & Audibility above the scene, duration outliers, transcription check (later components) & Rule; ASR \\
     & Frames checked against the answer; contradicted items dropped (Ego-Exo4D) & Vision-language model \\
    Splits & Training and evaluation share no source video; training items overlapping the evaluation benchmarks removed (later components) & Rule \\
    \bottomrule
  \end{tabular}
\end{table*}

\section{Evaluation Details}
\label{app:evaluation-details}

The primary results use gpt-oss-20B for answer grading.
QIVD uses answer-correctness grading, and EgoConv uses semantic
answer accuracy. OmniMMI pools correctness decisions across the
evaluated interaction tasks. AudioMC pools decisions for individual
answer-quality criteria, referred to as rubrics. We report the criterion
pass rate: the number of passed rubric checks divided by the total number
of checks. \bench{} holds out conversation and question IDs from \dataset{}
and
carries generated responses forward in multi-turn evaluation.

On \bench{}, single-turn and multi-turn evaluation use the corresponding
causal input protocols. Multi-turn evaluation carries the model's
generated answers forward as dialogue history.
Each evaluated conversation contains up to four question--answer turns.

\paragraph{Evaluation sets.}
QIVD and single-turn
\bench{} contain one spoken question per video, embedded in its audio track.
EgoConv and OmniMMI ask text questions over a video stream: at each turn the
model receives the video visible at that turn, the earlier questions, and its
own earlier answers. For OmniMMI, the reported score pools the dynamic state
grounding (SG), multi-turn dependency (MD), and speaker identification (SI)
tasks. AudioMC conversations are audio only, with fixed reference history, and
each final response is checked against the conversation's rubric items. Each
evaluation run generates and grades every item; no items are skipped.

\paragraph{Generation.}
All models decode greedily with up to 256 new tokens. Video is sampled at
2 fps with at most 45 frames, and audio follows each backbone's input
configuration (Appendix~\ref{app:input-configuration}); AudioMC provides audio
only. Nemotron is served with vLLM with reasoning disabled. If a long Gemma-4
input exceeds GPU memory, it is retried with half the frames, down to 8, and
then with the audio limited to its most recent 240 seconds, halved down to
30 seconds.

\paragraph{Grading.}
All graders use gpt-oss-20B. For QIVD, EgoConv, OmniMMI, and \bench{}, the
grader receives the question, the reference answer, and the model's answer, and
decodes at temperature 0. QIVD and single-turn \bench{} use a binary
correctness judgment with two deterministic rules: a response that declines or
stays silent is correct only when the reference also declines, and for yes/no
references, a response with the same polarity that does not contradict the
reference is correct. EgoConv and OmniMMI use a factual-consistency prompt
adapted from the QIVD grader, with high reasoning effort; the prompt treats
staying silent as correct when the reference expects it. Multi-turn \bench{}
marks a turn incorrect when the answer contradicts the reference, answers a
different question, is empty, refuses, or states facts the reference does not
support. AudioMC uses the per-rubric judge prompt from its dataset card: the
grader reads the conversation and one rubric item and decides whether the final
response meets it, and empty or failed responses fail all of their rubric
items. Grader calls that return errors are repeated until every item has a
decision.

\end{document}